\documentclass[letterpaper, 10 pt, conference]{ieeeconf}

\IEEEoverridecommandlockouts
\usepackage[T1]{fontenc}
\usepackage{microtype}
\usepackage{graphicx}
\usepackage{placeins}
\usepackage{subcaption}
\usepackage{booktabs}
\usepackage{fontawesome5}
\usepackage[table]{xcolor}
\usepackage{cite}
\usepackage{amsmath,amssymb}
\makeatletter
\let\NAT@parse\undefined
\makeatother
\usepackage{hyperref}

\title{\LARGE \bf
TaskJev: Streaming Execution Monitoring for Hierarchical Robotic Agents
}

\newif\ifanonymous
\anonymousfalse 

\ifanonymous
\author{Anonymous Authors
\thanks{Authors are anonymized for double-anonymous peer review.}%
}
\else
\author{Jingqiu Wu, Lei Yao, Yirui Zhou, Lap-Pui Chau, and Yi Wang$^{*}$
\thanks{Jingqiu Wu, Lei Yao, Yirui Zhou, and Lap-Pui Chau are with the Department of Electrical and Electronic Engineering, The Hong Kong Polytechnic University, Hong Kong, China.}%
\thanks{Yi Wang is with the China Telecom Singapore Innovation Research Institute, Singapore.}%
\thanks{$^{*}$Corresponding author: Yi Wang (yiwang@chinatelecomglobal.com).}%
}
\fi

\IEEEaftertitletext{%
    \vspace{-0.5em}
    \begin{minipage}{\textwidth}
        \centering
        \includegraphics[width=0.85\textwidth]{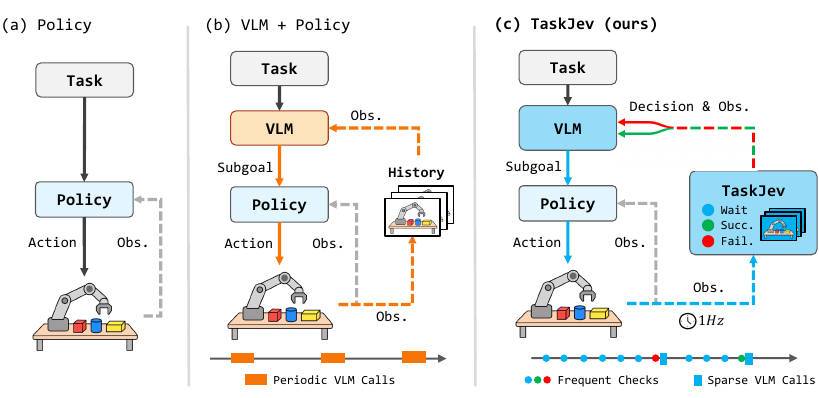}
        \captionof{figure}{\textbf{Execution monitoring for robotic agents.} (a)~A standalone policy acts on the task instruction and current observations. (b)~A vision-language model (VLM) plans subgoals and periodically reviews execution. (c)~TaskJev scores \textit{Wait}, \textit{Success}, and \textit{Failure} from the same stream of observations. The policy continues locally until the agent confirms completion or the need for replanning.}
        \label{fig:teaser}
    \end{minipage}
    \vspace{1.0em}
}

\begin{document}

\maketitle
\thispagestyle{empty}
\pagestyle{empty}

\begin{abstract}
Hierarchical robotic agents typically monitor execution progress by periodically querying a vision-language model (VLM). However, this paradigm frequently blocks the agent loop, incurs high API costs, and suffers from limited recognition accuracy. To address this limitation, we present TaskJev, a streaming verifier that scores continued execution, subgoal completion, and failure intervention from visual history. Trained on existing robotic manipulation datasets, TaskJev learns when to intervene and reliably distinguishes among the predefined states (\textit{Wait}, \textit{Success}, and \textit{Failure}). For long-context efficiency, it retains recent details in a bounded attention window while recurrently compressing earlier states. We integrate TaskJev into a robotic agent and validate its reliability in closed-loop execution. Across three simulation benchmarks, TaskJev improves task performance and reduces VLM calls relative to periodic monitoring. As history grows, scoring latency stays nearly constant without notable score degradation. On an AgileX Piper arm, TaskJev achieves a 58.3\% relative improvement in success rate over periodic VLM monitoring while reducing completion time and VLM calls.
\end{abstract}

\section{Introduction}
\label{sec:intro}
Hierarchical robotic agents coordinate low-level policies through high-level planning to accomplish long-horizon manipulation tasks. A vision-language model (VLM) decomposes a task into a sequence of language subgoals based on the user's instruction and scene observations, while a vision-language-action (VLA) policy translates the current subgoal and visual observations into robot-executable actions. Reliable operation of this closed loop relies on execution monitoring, i.e., continuously determining whether the current subgoal should continue, advance to the next subgoal, or be interrupted for failure recovery~\cite{volo}. However, execution monitoring in long-horizon manipulation faces three competing requirements: (i)~frequent, low-latency responsiveness, enabling timely advancement upon subgoal completion and early interruption upon policy failure to avoid wasted execution time or irreversible errors; (ii)~long-horizon temporal context awareness, as execution states can rarely be distinguished from a single frame alone and require reasoning over the accumulating visual history; and (iii)~low computational and API overhead, ensuring that memory usage, inference latency, and external call costs do not grow significantly when a subgoal lasts.

Existing monitoring paradigms fail to meet all three requirements simultaneously. Conventional agents monitor execution by periodically querying the high-level VLM. Despite the VLM's general semantic understanding, each check must repeatedly process the accumulating visual history and generate text, posing significant latency, memory, and API costs. This overhead forces longer polling intervals, resulting in delayed subgoal transitions and failure recovery. Another category of work employs specialized lightweight runtime monitors. However, because they are not designed specifically for robotic agents, their control semantics are typically incomplete. Failure detectors raise alarms only upon errors without identifying subgoal completion, whereas progress or reward models estimate completion without dedicated failure-detection mechanisms, leaving neither able to independently drive the loop of a robotic agent.

To tackle these bottlenecks, we restructure the hierarchical robotic agent around a decoupled, event-driven closed loop and introduce TaskJev, a local streaming model for real-time execution verification (Figure~\ref{fig:teaser}). First, to balance frequent responsiveness and complete three-state control, our orchestrator separates high-frequency monitoring from sparse VLM reasoning with our evaluation model TaskJev. Second, to preserve long-horizon temporal history under bounded memory and constant low latency, TaskJev adopts a streaming memory design that continuously compresses earlier observations into a compact historical state. Finally, to eliminate the latency and output instability introduced by LLM-based text generation, TaskJev employs a parallel option-scoring mechanism that directly outputs probabilities over the three control actions, trained with unified supervision across multi-source robotic execution data.

We systematically evaluate this framework with a VLA policy across diverse simulation benchmarks as well as a real-robot environment. In simulation, TaskJev achieves stronger task performance than VLM-based monitoring and alternative runtime verifiers across diverse benchmarks, while significantly reducing VLM API call rates and shortening completion times on successful episodes. Efficiency evaluations further indicate that as context grows, TaskJev effectively avoids sharp growth in overhead with execution duration. On real-robot manipulation tasks, TaskJev also consistently improves task success rates while reducing both completion times and VLM API call counts.

\section{Related Work}
\label{sec:related}

\subsection{Hierarchical Robotic Agents}

Hierarchical robotic agents combine language-level planning with low-level policy control. Hi Robot translates complex instructions and user feedback into commands for a language-conditioned policy~\cite{hirobot}, whereas VoLo orchestrates interruptible policies alongside perception tools~\cite{volo}. RACER uses an online VLM supervisor to supply corrective language guidance~\cite{racer}. To avoid blocking on a slow VLM brain, recent frameworks offload verification into local modules: RoboDuo embeds a compact completion verifier inside retry loops without failure supervision~\cite{roboduo}, while SEEK pairs code-based execution with task-specific geometric predicates and kinematic rules~\cite{seek}. Following these studies, we further note that termination conditions are a key design choice~\cite{hivlastudy}. TaskJev delivers frequent execution-state judgments while retaining the VLM for planning and recovery, thereby providing reliable progress information for hierarchical robotic agents.

\subsection{Runtime Monitoring and Progress Estimation}

Runtime monitors rely on diverse data sources to track task execution state. Sentinel combines temporal action consistency with VLM-based assessments of task progress~\cite{sentinel}. Code-as-Monitor generates executable spatiotemporal constraints and evaluates them using tracked geometric elements~\cite{codeasmonitor}. Policy-specific failure detectors such as SAFE~\cite{safe}, FIPER~\cite{fiper}, and VLA-FAIL~\cite{vlafail} predict failures from internal VLA representations or inconsistencies across action chunks. Meanwhile, generative failure reasoners such as REFLECT~\cite{reflect}, AHA~\cite{aha}, and RoboFAC~\cite{robofac} decode free-text failure diagnoses that are too slow for control-frequency loops and omit subgoal completion.

Visual progress and outcome estimators assess task status from RGB observations. SuccessVQA~\cite{successvqa} and GVL~\cite{gvl} focus on post-hoc success detection or offline progress estimation. Robometer scales general-purpose robotic reward modeling via frame-level progress supervision and trajectory comparisons~\cite{liang2026robometerscalinggeneralpurposerobotic}, while REMORA uses recurrent visual memory to track progress through errors and recovery~\cite{remora}. Glancer~\cite{glancer} processes binary queries over recent context to predict completion and anomaly probabilities. In contrast, designed specifically for closed-loop robotic agents, TaskJev maintains a streaming memory and predicts a three-state distribution.

\subsection{Jev-based Decision Models}

Rather than generating free-form text autoregressively, Jev-based ``System One'' decision models map unstructured inputs and typed queries directly to calibrated probabilities over predefined options in a single forward pass.  API services such as TypeSafe's Jev~\cite{typesafejev}, Gemini Decision~\cite{geminidecision}, and OpenAI Decisions~\cite{openaidecisions} established this paradigm for fast structured routing and classification, and recent open-weight models have extended it to multimodal domains. JEV-27B-VL~\cite{jev27bvl} equips a 27B vision-language backbone with a decision adapter to pair single-pass visual option scoring with on-demand reasoning, OmniJev~\cite{omnijev} generalizes parallel multi-option scoring across text, images, and videos, and Valen-Decision~\cite{valen} employs block-bidirectional attention to jointly evaluate multiple typed decisions and visual grounding over shared multimodal contexts. Most closely related to temporal perception, VideoJev~\cite{videojev} adapts System One decision modeling to video understanding and interaction by unifying temporal grounding and multiple-choice video QA with cached inference. However, these general-purpose models target offline multimodal queries or fixed clips rather than closed-loop robotic execution monitoring over continuously growing streams. TaskJev builds on OmniJev's option-scoring formulation and tailors it to online manipulation by coupling it with persistent streaming memory compression and three-state execution supervision.
\section{Method}
\label{sec:method}

\begin{figure*}[t]
    \centering
    \includegraphics[width=0.9\textwidth]{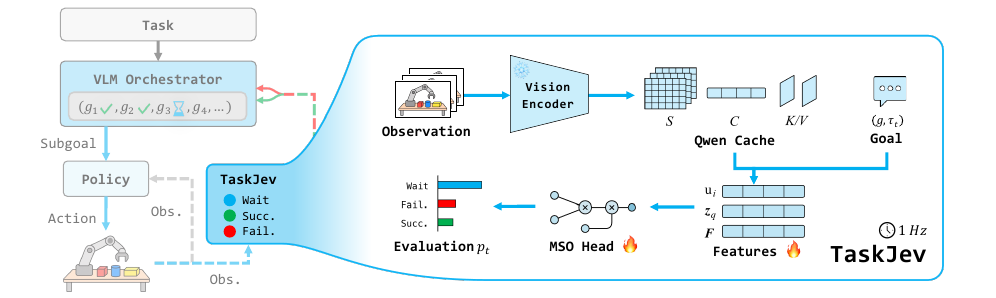}
    \caption{\textbf{TaskJev real-time verifier within the VLM orchestrator.} Timestamped observations update a persistent cache $(S,C,K,V)$, with $S$ storing compressed historical context. At each judgment, Qwen processes the query $(g,\tau_t)$ and each candidate $i$ using temporary copies of this cache. The resulting representations $u_i$ and $z_q$, together with language-model features $F$, pass into the MSO head, whose output probabilities $p_t$ drive the VLM orchestrator's subgoal transitions and replanning.}
    \label{fig:taskjev_overview}
\end{figure*}

\subsection{Event-Driven Agentic Framework}
\label{sec:agent_algorithms}

We structure hierarchical manipulation around an event-driven orchestrator that decouples continuous execution monitoring from sparse high-level VLM reasoning. Given a task, the VLM decomposes it into an ordered subgoal list $P$. While a VLM-monitored agent periodically blocks to query the VLM over the active subgoal $g$ and accumulated visual history $H$, our framework delegates high-frequency verification to a local monitor $J$ (TaskJev), reserving the VLM for task planning, failure recovery, and final completion verification.

At each check, $J$ predicts a probability distribution over the three-state action space $\mathcal{C}=\{\mathrm{F},\mathrm{S},\mathrm{W}\}$: wait ($\mathrm{W}$) permits the low-level policy to continue locally; success intervention ($\mathrm{S}$) terminates the active policy and notifies the VLM to do further checks to remove $g$ from $P$ and advance to the next subgoal; and failure intervention ($\mathrm{F}$) interrupts execution to invoke VLM replanning.

To convert from scores to actions, the orchestrator acts on persistent indication of a transition. Let $t_k$ index the observation at the $k$th check of $g$. To avoid transient errors, an action is executed only when the same transition is triggered for $m$ consecutive checks, with $m=2$ in our implementation. Specifically, the orchestrator confirms $c\in\{\mathrm{S},\mathrm{F}\}$ when the minimum score over the latest $m$ checks reaches the threshold, i.e.,
\begin{equation}
 \min_{0\leq j<m} p_{t_{k-j}}^c \geq \theta,\quad k\geq 3,
 \label{eq:confirm}
\end{equation}
where $\theta$ denotes the confirmation threshold. Since $p_t^{\mathrm{S}}+p_t^{\mathrm{F}}=1-p_t^{\mathrm{W}}$, at most one event can reach a threshold $\theta>1/2$ at any check. Until either event satisfies Eq.~\eqref{eq:confirm}, the policy continues by default. For example, the robot can retry a grasp even when Failure temporarily outranks Wait for one check.

Once $P$ becomes empty, the VLM performs a final check to confirm overall task completion.

\subsection{Streaming Memory and Scoring}
\label{sec:history}

To enable high-frequency verification within bounded memory and latency, TaskJev combines a hybrid streaming vision-language backbone with a non-autoregressive parallel option-scoring head (Figure~\ref{fig:taskjev_overview}). For an active subgoal $g$ at observation time $\tau_t$, the available visual history is
\begin{equation}
 H_t=\bigl((I_0,\tau_0),\ldots,(I_t,\tau_t)\bigr),
 \label{eq:history}
\end{equation}
where $I_t$ is an RGB observation and timestamps $\tau_t$ are measured from the onset of $g$.

Instead of re-encoding $H_t$ at every check, TaskJev maintains a persistent hybrid cache $(S,C,K,V)$ across successive judgments. Fixed-dimensional recurrent states $S$ compress earlier observations into compact long-horizon memory, while short convolutional states $C$ and bounded recent attention keys and values $K,V$ preserve fine-grained short-term context. Each timestamped frame updates this cache incrementally upon arrival, keeping stored context bounded.

To avoid autoregressive decoding overhead and output instability during frequent checks, TaskJev evaluates all controller actions $c\in\mathcal{C}$ in parallel over a temporary copy of $(S,C,K,V)$. Given the query $(g,\tau_t)$, the backbone extracts a query representation $z_q$ and, for each candidate option $c$, produces its closing-marker representation $u_c$ together with a summary of language-model log-probability features $F_c$. The option-scoring head maps $(u_c, z_q, F_c)$ to candidate logits, and a softmax over $\mathcal{C}$ yields the action probabilities $p_t^c$ for the orchestrator.

\subsection{Unified Supervision and Optimization}
\label{sec:data}

To align training with online execution and maximize trajectory utilization, multiple timestamped queries are constructed from each execution episode by slicing prefixes up to distinct observation times $\tau_t$.

Because robotic manipulation data sources exhibit diverse annotation granularities, our supervision framework unifies two label formats. Queries with explicit three-state labels directly supervise the predicted probability of the corresponding action ($\mathrm{F}$, $\mathrm{S}$, or $\mathrm{W}$). Queries with binary completion labels, used when completion status is known but exact intervention timing is uncertain, instead supervise the success probability $p_t^{\mathrm{S}}$ for completed states and the combined non-completion probability $p_t^{\mathrm{F}}+p_t^{\mathrm{W}}$ for incomplete states.

Throughout training, the pretrained backbone weights and visual encoder remain frozen to preserve general multimodal grounding while keeping adaptation lightweight. Optimization proceeds in two stages over continuous observation streams. We first train only the option-scoring head to calibrate the decision boundary, and then jointly fine-tune a parameter-efficient adapter alongside the scoring head. Specific model instantiation, training datasets, and optimization hyperparameters are detailed in Section~\ref{sec:impl_details}.

\section{Experiments}
\label{sec:experiment}

We evaluate TaskJev within a VoLo-derived orchestrator~\cite{volo} across three simulation benchmarks and real-robot manipulation tasks.

\subsection{Implementation and Training Details}
\label{sec:impl_details}

\subsubsection{Model Instantiation}
TaskJev is instantiated on the hybrid streaming backbone Qwen3.5-4B~\cite{qwen35} paired with OmniJev's non-autoregressive MSO option-scoring head~\cite{omnijev}. The recent attention key--value cache $(K,V)$ is capped at 8,192 tokens, and each candidate branch extracts a six-dimensional log-probability feature vector $F_c\in\mathbb{R}^6$. Unused components from OmniJev's architecture, such as its cumulative-link ordinal head for ordered rating scales, are omitted while retaining the categorical MSO scoring head.

\subsubsection{Training Data}
The training corpus comprises 65,899 training queries, 3,442 validation queries, and 3,667 test queries (Table~\ref{tab:dataset}), partitioned at the episode level so that no trajectory is shared across splits. Representative failure examples are shown in Figure~\ref{fig:dataset_examples}. Multiple queries are sampled from each episode via prefix slicing (e.g., extracting the first 5\,s and 8\,s of a video to represent execution states at those respective timestamps), aligning the training class distribution with online deployment. The data are compiled from three sources:

\textit{AgiBot IL~\cite{agibot}:} Human takeover annotations allow labels to be constructed from both the presence and timing of interventions. Observations at task completion provide success examples, observations immediately preceding a human takeover provide failure-intervention labels, and intermediate observations from successful executions receive wait labels. Episodes with uncertain intervention timing instead provide binary completion labels.

\textit{RoboReward~\cite{roboreward}:} Task-conditioned video assessments span five reward levels of completion. Level-five annotations yield positive completion labels, whereas levels one through four provide negative completion labels, strengthening supervision around near-complete states.

\textit{REASSEMBLE~\cite{reassemble}:} Stage-level assembly trajectories covering insertion, removal, and placement define individual language-conditioned subgoals paired with annotated outcomes used to construct supervision labels.

\begin{table}[t]
 \centering
 \small
 \caption{Query counts across data sources and splits.}
 \label{tab:dataset}
 \begin{tabular}{@{}lrrrr@{}}
 \toprule
 Source & Train & Val & Test & Total\\
 \midrule
 AgiBot IL & 55,777 & 2,912 & 3,196 & \textbf{61,885}\\
 RoboReward & 6,688 & 200 & 200 & \textbf{7,088}\\
 REASSEMBLE & 3,434 & 330 & 271 & \textbf{4,035}\\
 \midrule
 \textbf{Total} & \textbf{65,899} & \textbf{3,442} & \textbf{3,667} & \textbf{73,008}\\
 \bottomrule
 \end{tabular}
 \par\vspace{0.8em}
 \includegraphics[width=\linewidth]{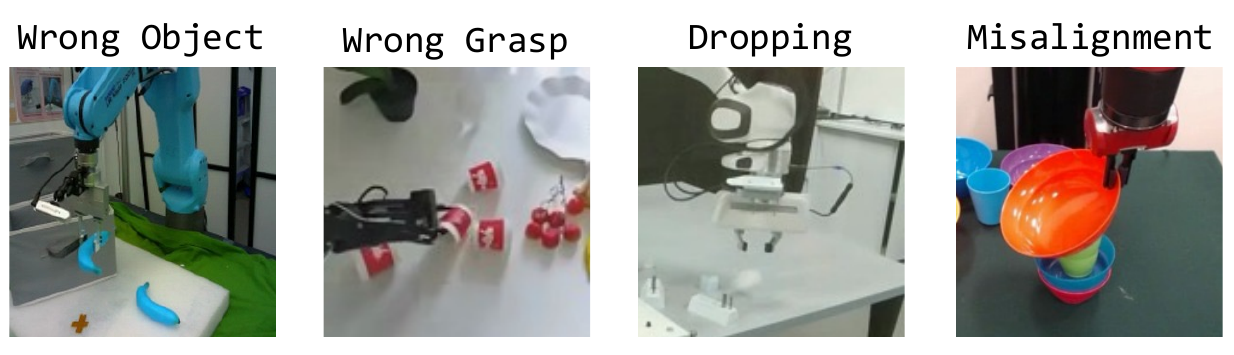}
 \captionof{figure}{\textbf{Representative failure examples from the training corpus.} Typical failure modes include wrong object\cite{roboreward}, wrong grasp\cite{agibot}, dropping\cite{reassemble}, and misalignment\cite{roboreward}.}
 \label{fig:dataset_examples}
\end{table}

\subsubsection{Optimization}
Training is initialized from the inherited OmniJev LoRA adapter and scoring head. Keeping the backbone weights and visual encoder frozen throughout, we first train only the scoring head for three epochs and then jointly fine-tune the LoRA adapter and scoring head for two epochs over continuous observation streams with a global effective batch size of 32.

\begin{figure*}[!p]
    \centering
    \includegraphics[width=0.97\textwidth]{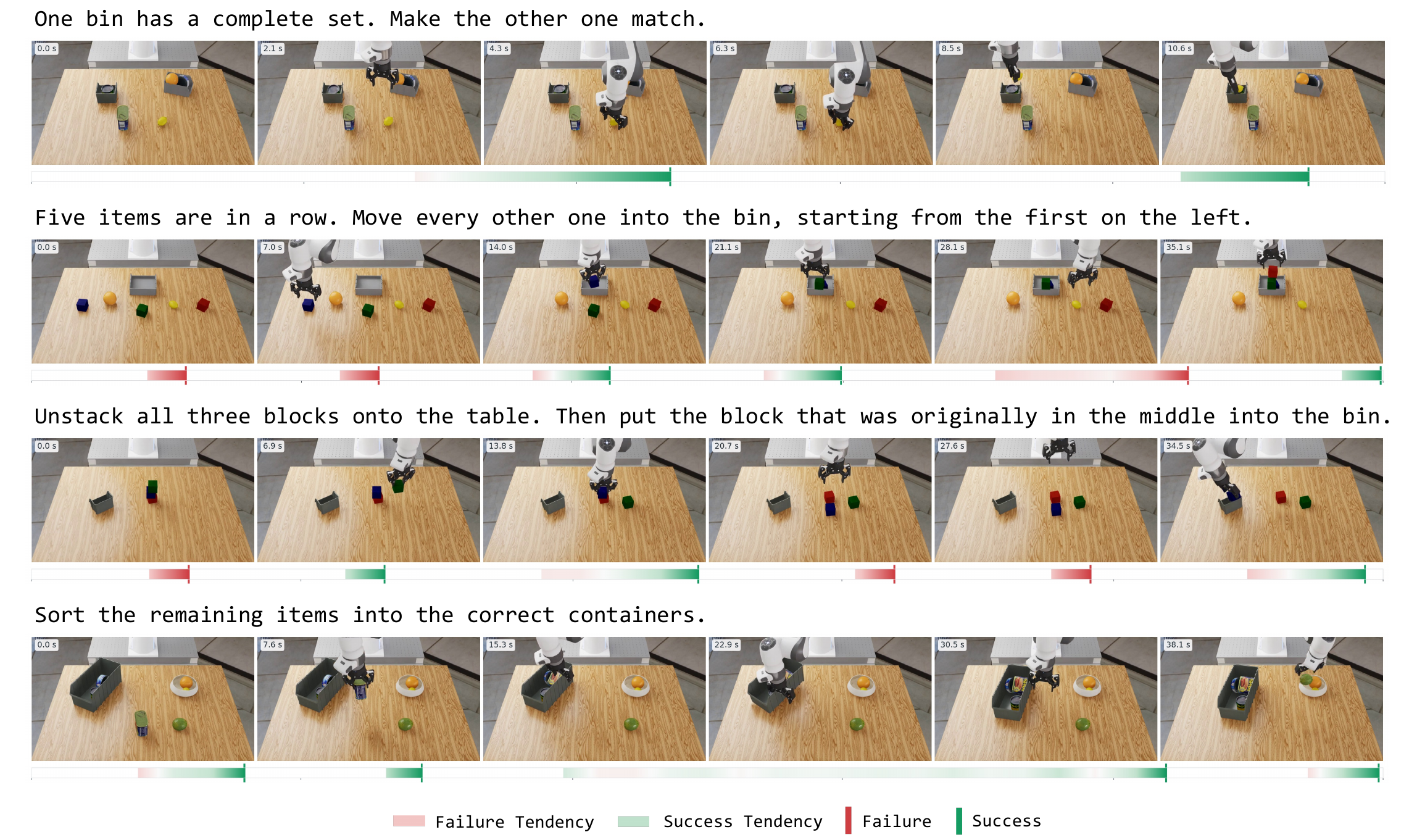}
    \caption{\textbf{RoboVoLo simulation rollouts in Isaac Sim.} Each row pairs a task instruction with timestamped observations from a single execution. The timelines plot failure and success tendencies, with red and green markers indicating the corresponding judgments.}
    \label{fig:robovolo_rollouts}
    \par\vspace{0.8em}
    \includegraphics[width=\textwidth]{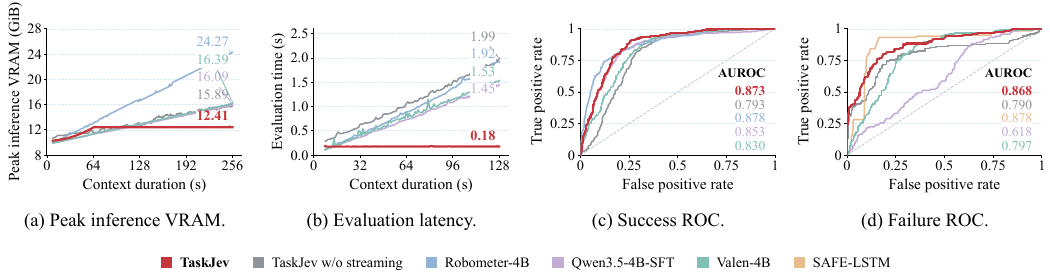}
    \caption{\textbf{Streaming efficiency on 1$\times$RTX 5090 and ROC evaluation in simulation.}}
    \label{fig:streaming_efficiency}
    \par\vspace{0.8em}
    \begingroup
\centering
\newcommand{\MetricIcon}[1]{\makebox[1.3em][c]{\textcolor{black!75}{#1}}}
\captionof{table}{\textbf{Simulation benchmark results across seven monitoring configurations.} Red and orange bold denote the \textcolor{red}{\textbf{best}} and \textcolor{orange}{\textbf{second-best}} values in each comparison row, respectively. Metrics: \textcolor{black!75}{\faCheckCircle[regular]}~task success rate, \textcolor{black!75}{\faClock[regular]}~mean time on successful episodes, and \textcolor{black!75}{\faCloud}~VLM API calls per simulated minute.}
\label{tab:sim_results}
\footnotesize
\setlength{\tabcolsep}{6.0pt}
\setlength{\aboverulesep}{0pt}
\setlength{\belowrulesep}{0pt}
\renewcommand{\arraystretch}{1.15}
\begin{tabular}{@{}ll|>{\columncolor{gray!10}}r>{\columncolor{gray!10}}r|rrrr|r@{}}
    \toprule
    & & \multicolumn{2}{c|}{\cellcolor{gray!10}\textbf{Agent + TaskJev}} & \multicolumn{4}{c|}{\textbf{Agent +}} & \\
    \cmidrule(lr){3-4}\cmidrule(lr){5-8}
    \textbf{Dataset} & \textbf{Metric} & \textbf{Proposed} & \textbf{w/o stream.} & \textbf{Robometer} & \textbf{SAFE} & \textbf{Valen-4B} & \textbf{Qwen3.5-4B-SFT} & \textbf{Agent} \\
    \midrule
    RoboVoLo & \MetricIcon{\faCheckCircle[regular]} Succ.\ (\%, incl.\ partial) $\uparrow$ & \textcolor{red}{\textbf{50.02}} & \textcolor{orange}{\textbf{50.00}} & 38.98 & 36.16 & 48.67 & 47.29 & 42.34 \\
             & \MetricIcon{\faCheckCircle[regular]} Succ.\ (\%) $\uparrow$ & \textcolor{orange}{\textbf{28.75}} & \textcolor{red}{\textbf{29.58}} & 27.92 & 25.42 & 26.25 & 22.92 & 24.17 \\
             & \MetricIcon{\faClock[regular]} Sim (s) $\downarrow$ & \textcolor{red}{\textbf{36.81}} & 37.91 & 42.43 & 57.29 & 46.38 & \textcolor{orange}{\textbf{37.12}} & 53.55 \\
             & \MetricIcon{\faClock[regular]} Wall (s) $\downarrow$ & \textcolor{red}{\textbf{361.76}} & 379.14 & 389.64 & 406.38 & \textcolor{orange}{\textbf{375.51}} & 585.52 & 400.66 \\
             & \MetricIcon{\faCloud} VLM/min $\downarrow$ & \textcolor{red}{\textbf{5.31}} & \textcolor{orange}{\textbf{5.37}} & 7.17 & 6.99 & 6.23 & 7.18 & 7.22 \\
    \midrule
    LIBERO-10 & \MetricIcon{\faCheckCircle[regular]} Succ.\ (\%) $\uparrow$ & \textcolor{orange}{\textbf{90.67}} & \textcolor{red}{\textbf{91.33}} & 82.00 & 72.00 & 88.33 & 69.67 & 84.33 \\
              & \MetricIcon{\faClock[regular]} Sim (s) $\downarrow$ & \textcolor{red}{\textbf{12.65}} & \textcolor{orange}{\textbf{12.80}} & 14.95 & 13.30 & 13.15 & \textcolor{orange}{\textbf{12.80}} & 13.25 \\
              & \MetricIcon{\faClock[regular]} Wall (s) $\downarrow$ & \textcolor{orange}{\textbf{22.64}} & \textcolor{red}{\textbf{22.12}} & 46.61 & 42.56 & 33.19 & 59.23 & 38.32 \\
              & \MetricIcon{\faCloud} VLM/min $\downarrow$ & \textcolor{red}{\textbf{7.84}} & \textcolor{orange}{\textbf{8.11}} & 18.54 & 12.20 & 8.64 & 14.27 & 14.55 \\
    \midrule
    RoboCerebra & \MetricIcon{\faCheckCircle[regular]} Succ.\ (\%, incl.\ partial) $\uparrow$ & \textcolor{orange}{\textbf{77.6}} & \textcolor{red}{\textbf{78.0}} & 31.1 & 59.6 & 68.1 & 48.2 & 75.7 \\
                & \MetricIcon{\faClock[regular]} Sim (s) $\downarrow$ & \textcolor{red}{\textbf{99.56}} & \textcolor{orange}{\textbf{101.28}} & 148.55 & 177.49 & 176.63 & 129.04 & 185.10 \\
                & \MetricIcon{\faClock[regular]} Wall (s) $\downarrow$ & \textcolor{red}{\textbf{163.05}} & \textcolor{orange}{\textbf{171.92}} & 319.03 & 282.30 & 289.64 & 452.84 & 269.63 \\
                & \MetricIcon{\faCloud} VLM/min $\downarrow$ & \textcolor{red}{\textbf{3.25}} & \textcolor{orange}{\textbf{3.27}} & 6.29 & 8.92 & 8.58 & 4.05 & 7.80 \\
    \bottomrule
\end{tabular}
\endgroup

\end{figure*}

\subsection{Simulation Experiments}
\label{sec:sim_experiments}

\subsubsection{Setup}
We evaluate all configurations across RoboVoLo~\cite{volo}, LIBERO-10~\cite{libero10}, and RoboCerebra~\cite{robocerebra} using a shared planner and low-level policy. Figure~\ref{fig:robovolo_rollouts} illustrates execution sequences and monitoring judgments for four RoboVoLo tasks.

\textit{Planner and policy:}
All seven configurations share the same publicly available Qwen-3.8-Max VLM for task decomposition and recovery, as well as the same $\pi_{0.5}$ for low-level execution~\cite{pi05}. The policy executes action chunks at a control frequency of 15\,Hz.

\textit{Benchmarks and protocols:}
On RoboVoLo, we evaluate a 12-task subset across 20 runs per task, in total 240 episodes per configuration. On LIBERO-10, we evaluate a 10-task subset with 30 trials per task, in total 300 episodes per configuration. On RoboCerebra, we evaluate 10 cases with 30 trials per case, in total 300 episodes per configuration.

\textit{Configurations:}
TaskJev monitors the active subgoal at 1\,Hz via its persistent cache, starting after a 3\,s warm-up and triggering subgoal advancement or VLM replanning once the corresponding probability reaches 0.8 for two consecutive checks. Under the same 1\,Hz sampling and 3\,s warm-up protocol, we evaluate two ablations: TaskJev w/o streaming, which disables the streaming cache, and Agent with Qwen3.5-4B-SFT, which replaces TaskJev with an autoregressively fine-tuned Qwen3.5-4B verifier. We also compare against three external monitors paired with the VLM planner: Agent with Robometer~\cite{liang2026robometerscalinggeneralpurposerobotic}, Agent with SAFE~\cite{safe}, and Agent with Valen-4B~\cite{valen}, a general-purpose Jev-based multimodal decision model. Finally, Agent serves as the VoLo~\cite{volo} VLM-monitoring baseline, querying Qwen-3.8-Max every $\ge$80 control steps.

\subsubsection{Evaluation}

Our evaluation metrics are designed to capture task completion, temporal efficiency, and inference cost across benchmarks. 

For task completion, RoboVoLo reports both complete-task success to measure reliability and a partial-credit task score to preserve sensitivity on long-horizon tasks where binary success is sparse. LIBERO-10 is evaluated by complete-task success rate, while RoboCerebra uses its partial-credit task score to reflect incremental multi-stage progress. 

For temporal efficiency, we report mean simulation time and mean wall-clock time averaged over each configuration's fully successful episodes, avoiding confounding fast execution with premature termination. Simulation time isolates trajectory efficiency from compute latency, whereas wall-clock time captures end-to-end responsiveness including all monitoring and VLM inference overhead. 

To quantify API cost independently of episode duration, we measure VLM API calls per simulated minute across all logged episodes. 

\subsubsection{Results}

Table~\ref{tab:sim_results} compares task performance across all three benchmarks. Relative to periodic VLM monitoring, TaskJev elevates the RoboVoLo partial-credit score from 42.34\% to 50.02\% and complete-task success from 24.17\% to 28.75\%, increases LIBERO-10 success from 84.33\% to 90.67\%, and improves RoboCerebra partial credit from 75.7\% to 77.6\%, consistently outperforming Robometer, SAFE, Valen-4B, and the autoregressive Qwen3.5-4B-SFT. Across successful episodes, TaskJev attains the lowest mean simulation time on all three benchmarks (36.81\,s on RoboVoLo, 12.65\,s on LIBERO-10, and 99.56\,s on RoboCerebra) as well as the lowest mean wall-clock time on RoboVoLo (361.76\,s) and RoboCerebra (163.05\,s). On LIBERO-10, where mean simulation times remain similar across configurations due to task simplicity, TaskJev (22.64\,s) matches TaskJev w/o stream.\ (22.12\,s) in wall-clock time and substantially outperforms periodic VLM monitoring (38.32\,s) and the remaining baselines. Moreover, by absorbing routine wait states locally and invoking the VLM only upon necessary transitions, TaskJev reduces VLM API calls per simulated minute from 7.22 to 5.31 on RoboVoLo, 14.55 to 7.84 on LIBERO-10, and 7.80 to 3.25 on RoboCerebra.

To isolate the impact of streaming state compression, we benchmark TaskJev against its non-streaming ablation on the same sampled video stream. As shown in Figure~\ref{fig:streaming_efficiency}(a,b), TaskJev's peak VRAM plateaus at 12.41\,GiB and its scoring latency remains nearly constant at 0.18\,s over extended context durations, whereas the non-streaming ablation escalates to 15.89\,GiB in memory and 1.99\,s in latency due to full-context re-encoding. Despite this substantial efficiency gain, TaskJev closely tracks the non-streaming ablation across all three benchmarks, differing by less than one percentage point in complete-task success (28.75\% vs.\ 29.58\% on RoboVoLo; 90.67\% vs.\ 91.33\% on LIBERO-10) and partial-credit scores (77.6\% vs.\ 78.0\% on RoboCerebra). Streaming compression thus preserves task capability while bounding memory and latency.

We further assess frame-level decision quality by sampling rollout frames from LIBERO-10, manually annotating success and failure timestamps, and plotting the resulting AUROC curves in Figure~\ref{fig:streaming_efficiency}(c,d). TaskJev achieves an AUROC of 0.873 for success and 0.868 for failure, performing on par with Robometer on success (0.878) and SAFE on failure (0.878), both of which are specialized models in their respective domains.

\subsection{Real-Robot Experiments}
\label{sec:real_experiments}

\subsubsection{Setup}
We compare TaskJev with VLM-based monitoring on an AgileX Piper arm across three tasks. These tasks include sorting loose objects into baskets according to examples already placed in them, placing every other object from an initial row into a basket starting from the left, and gathering all fruits into the left basket before transferring the fruit originally in the middle to the right basket. Each configuration is evaluated over 30 episodes per task. Both configurations share the same Piper-adapted $\pi_{0.5}$ policy and the publicly available Qwen-3.8-Max VLM.

\begin{figure*}[!t]
    \centering
    \begingroup
    \centering
    \footnotesize
    \captionof{table}{\textbf{Real-robot results on the AgileX Piper arm.} Each configuration is evaluated over 30 episodes per task. Success rates are computed over all episodes (with successful/total counts in parentheses), whereas wall-clock time and VLM calls are averaged over fully successful episodes. The \textbf{All} row pools episodes across tasks, and red bold marks the \textcolor{red}{\textbf{better}} value in each comparison.}
    \label{tab:real_robot_results}
    \setlength{\tabcolsep}{3pt}
    \begin{tabular*}{\textwidth}{@{\extracolsep{\fill}}lrrrrrr@{}}
        \toprule
        & \multicolumn{2}{c}{\textbf{Success rate (\%)}} & \multicolumn{2}{c}{\textbf{Wall-clock time (s)}} & \multicolumn{2}{c}{\textbf{VLM calls/episode}} \\
        \cmidrule(lr){2-3}\cmidrule(lr){4-5}\cmidrule(lr){6-7}
        Task & Agent + TaskJev & Agent & Agent + TaskJev & Agent & Agent + TaskJev & Agent \\
        \midrule
        Every other item & \textcolor{red}{\textbf{30.00}} (9/30) & 16.67 (5/30) & \textcolor{red}{\textbf{87.33}} & 129.20 & \textcolor{red}{\textbf{3.89}} & 6.60 \\
        Sort by examples & \textcolor{red}{\textbf{20.00}} (6/30) & 13.33 (4/30) & \textcolor{red}{\textbf{100.50}} & 210.75 & \textcolor{red}{\textbf{3.50}} & 6.25 \\
        Original middle fruit & \textcolor{red}{\textbf{13.33}} (4/30) & 10.00 (3/30) & \textcolor{red}{\textbf{328.50}} & 415.33 & \textcolor{red}{\textbf{7.75}} & 11.00 \\
        \midrule
        \textbf{All} & \textcolor{red}{\textbf{21.11}} (19/90) & 13.33 (12/90) & \textcolor{red}{\textbf{142.26}} & 227.92 & \textcolor{red}{\textbf{4.58}} & 7.58 \\        
        \bottomrule
    \end{tabular*}
\endgroup

    \par\vspace{0.8em}
    \includegraphics[width=\textwidth]{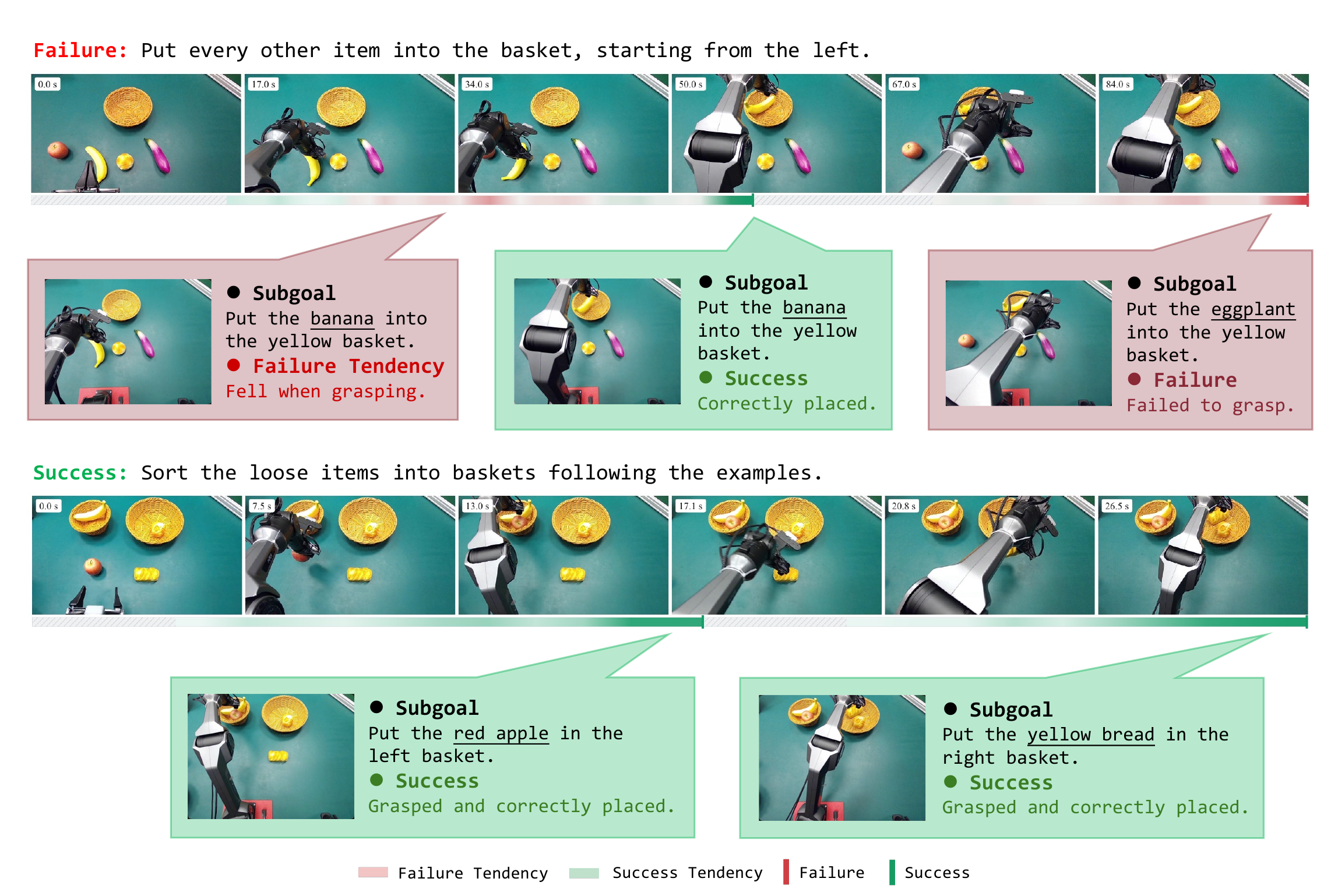}
    \caption{\textbf{Representative real-robot execution sequences on the AgileX Piper arm.} Top: a failed rollout of the \textit{every other item} task, where TaskJev flags a transient failure tendency when the banana slips during grasping, confirms subgoal success after recovery, and triggers a failure intervention when the eggplant grasp fails. Bottom: a successful rollout of the \textit{sort by examples} task, where TaskJev detects consecutive subgoal completions for placing the red apple and yellow bread.}
    \label{fig:real_robot_rollouts}
\end{figure*}

\subsubsection{Evaluation}
Task success is assessed manually from recorded videos using predefined final-state criteria for each task. Success rates are computed over all episodes. Mean wall-clock completion time and VLM API calls per episode are averaged over fully successful episodes.

\subsubsection{Results}
Table~\ref{tab:real_robot_results} summarizes the real-robot evaluation, and Figure~\ref{fig:real_robot_rollouts} illustrates representative failed and successful executions with annotated subgoals and TaskJev judgments. Consistent with our simulation findings, TaskJev improves success rates across all three real-robot tasks relative to periodic VLM monitoring, elevating pooled success from 13.33\% (12/90) to 21.11\% (19/90). Across successful episodes, TaskJev concurrently reduces mean wall-clock completion time from 227.92\,s to 142.26\,s and mean VLM API calls per episode from 7.58 to 4.58 by evaluating ongoing execution locally rather than querying the VLM at fixed intervals.

\section{Conclusion}
\label{sec:conclusion}

We presented an event-driven agentic execution framework that decouples real-time execution verification from sparse high-level VLM planning and recovery, instantiated with TaskJev, a real-time execution-state verifier that maintains compressed historical context alongside bounded recent token representations. By filtering routine execution locally and invoking the VLM only upon verified success or failure transitions, our framework improves task scores and completion times while significantly reducing multimodal API usage and maintaining low per-check latency and bounded memory across RoboVoLo, LIBERO-10, and RoboCerebra. Experiments on an AgileX Piper arm further demonstrate its effectiveness in real-robot multi-step manipulation.

At the same time, our results highlight clear limitations. Gains over VLM-based monitoring remain modest on challenging benchmarks such as RoboCerebra, and our ablation shows that streaming state compression still hinders the performance of TaskJev on challenging tasks. Future work will therefore focus on stronger streaming memory retention and training strategies to close this accuracy gap under complex, long-horizon criteria without sacrificing online inference efficiency.

\ifanonymous
\else
\section*{ACKNOWLEDGMENT}
This publication was supported by The Hong Kong Polytechnic University through the Undergraduate Research and Innovation Scheme. The research work described in this paper was conducted in the JC STEM Lab of Machine Learning and Computer Vision funded by The Hong Kong Jockey Club Charities Trust. This research received partial support from the Global STEM Professorship Scheme from the Hong Kong Special Administrative Region.
\fi

\FloatBarrier
\bibliographystyle{IEEEtran}
\bibliography{main}

\end{document}